\documentclass[]{fairmeta}
\usepackage{booktabs}
\usepackage{colortbl}
\usepackage{pifont}
\usepackage{amsmath}
\usepackage{enumitem}
\usepackage{algorithm}
\usepackage{algorithmic}

\definecolor{crestnavy}{HTML}{183FA8}
\definecolor{crestice}{HTML}{E8F0F8}
\definecolor{crestgray}{HTML}{94A3B8}
\newcommand{\cmark}{{\color{crestnavy}\ding{51}}}
\newcommand{\xmark}{{\color{crestgray}\ding{55}}}

\title{CREST: Self-Evolving LLMs via Reference-Solution-Free Optimization Environments}

\author{Kevin Phuong}
\affiliation{Meta}

\abstract{A central challenge in recursive self-improvement (RSI) is providing reliable feedback when language models generate their own training problems. When verification requires an answer key, a model is limited to problems it already knows how to solve. We introduce \textbf{CREST} (Continuous Reference-free Environment Self-Training), a self-training framework built on self-generated, continuously scored optimization environments requiring no stronger teacher, reference solutions, or external document corpus. The key insight is that a model can specify how to measure an improvement before it can demonstrate one. A proposer writes each problem, a feasible baseline, and an executable verifier that checks constraints and scores candidate solutions. In our first instantiation, \textbf{CREST-Frozen}, the proposer stays fixed while the solver learns through reinforcement learning (RL) to beat these baselines, promoting its own discoveries into progressively harder targets. Empirically, CREST-Frozen improves Qwen3-8B across external optimization and coding benchmarks, lifting AlgoTune speedups past Qwen3-Coder-30B-A3B-Instruct, more than tripling valid CUDA kernel generation on KernelBench-40, and transferring to discrete pass/fail coding on APPS and LiveCodeBench ($+$7.4 percentage points), whereas RL on human-authored APPS problems degrades every other benchmark we tested below the base model. Controlled ablations further show that dropping reference solutions yields 2.8$\times$ as many active training tasks, and that crediting only strict improvements over the baseline prevents the degradation seen under unthresholded group-relative rewards on hidden optimization tasks. CREST therefore offers a practical, teacher-free and reference-free path toward scaling self-training without external training corpora.}

\date{December 29, 2026}
\correspondence{\email{kevinphuong@meta.com}}

\begin{document}

\maketitle

\section{Introduction}
\label{sec:intro}

Reinforcement learning with verifiable rewards (RLVR) has driven major advances in mathematical reasoning and coding with large language models \citep{shao2024deepseekmath,deepseek2025r1}. Scaling RLVR requires a continuing supply of challenging problems whose solutions can be evaluated reliably. As models improve, fixed benchmark tasks saturate and stop supplying learning signal. This has motivated recent work on recursive self-improvement (RSI), in which language models construct their own executable training environments and adapt them as the solver improves \citep{zhao2025absolute,spade2026,autoenvscaling2026}.

A central limitation of reference-based task generation is that the author must be able to solve each problem it poses. Consider a student trying to master physics by writing their own practice exams. If the student must also prepare a complete answer key, they can only include questions they already know how to answer. The same bottleneck arises when a language model must supply a passing reference solution, an execution-derived ground-truth target, or a consensus pseudo-label for every training task it generates \citep{zhao2025absolute,rzero2025,autoenvscaling2026}.

Continuous optimization offers a way to separate the ability to evaluate a solution from the ability to improve it. Given the coordinates of a set of stars, for example, it is straightforward to calculate how far a telescope must turn to observe them in a specified order. Finding an order that minimizes this motion can be considerably harder. Prior work has shown that language models can learn from continuous scores on human-authored optimization problems \citep{river2026}, raising the question of whether language models can improve their own capabilities by generating continuous optimization environments without reference solutions, external document corpora, or a stronger teacher.

\begin{figure}[!htbp]
  \centering
  \includegraphics[width=0.97\textwidth]{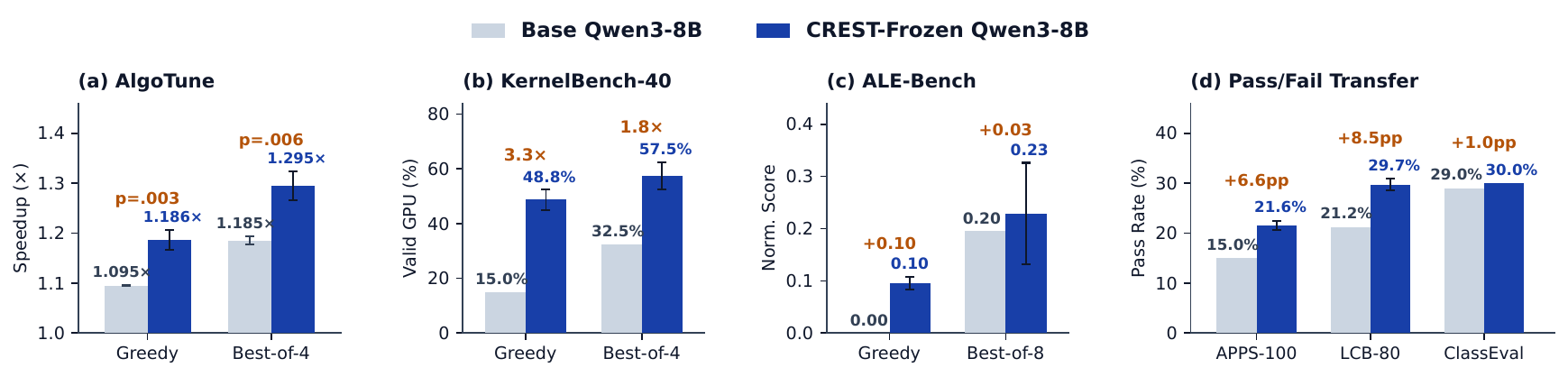}
  \vspace{1pt}
  \caption{CREST-Frozen improves Qwen3-8B on AlgoTune, KernelBench-40 (3.3$\times$ greedy CUDA validity at parity speedup), APPS-100, and LiveCodeBench-80, unlocks greedy feasibility on ALE-Bench, and preserves ClassEval without external data, references, or a teacher. Bars show mean $\pm$ SE ($n=8$ for AlgoTune/APPS/LCB; $n=2$ for KB/ALE/CE; panel (a) two-sided Welch $t$-test; Base AlgoTune shows 5-repeat timing SE).}
  \label{fig:hero}
  \vspace{2pt}
\end{figure}

We introduce \textbf{CREST} (Continuous Reference-free Environment Self-Training), a teacher-free framework for recursive self-improvement through self-generated, continuously scored optimization environments. For each task, a proposer writes a problem specification, a feasible baseline program, and an executable verifier. The baseline gives the solver a starting point rather than an answer key, while the verifier enforces hard constraints and measures how much a proposed solution improves on it. This makes it possible to train without a reference solution that beats the baseline, an external document corpus, or a teacher that knows how to solve the problem.

Our first instantiation, \textbf{CREST-Frozen}, keeps the proposer fixed while the solver and its training targets evolve. A frozen copy of the starting model generates environments from 24 brief, one-line domain cues (Appendix~\ref{app:impl}), and a second copy learns through reinforcement learning to improve on their baselines. We keep the proposer frozen because supervised fine-tuning collapses task diversity into a few templates (Appendix~\ref{app:extended}). Whenever the solver discovers a verified improvement, that program can become the baseline for the next round, allowing a single environment to support progressively more demanding targets.

Skills learned in these self-generated pure-Python environments transfer broadly to problems written by others (Figure~\ref{fig:hero}, Table~\ref{tab:main}). On 32 AlgoTune runtime-optimization tasks \citep{algotune2025}, CREST-Frozen on Qwen3-8B achieves higher greedy and best-of-four speedups than pretrained Qwen3-Coder-30B-A3B-Instruct, a larger mixture-of-experts model specialized for coding. Without GPU code in its RL training tasks, it also more than triples valid CUDA kernel generation on KernelBench-40 \citep{kernelbench2025}, unlocks greedy feasibility on ALE-Bench \citep{alebench2025}, and transfers to discrete pass/fail programming on APPS and LiveCodeBench \citep{hendrycks2021apps,jain2024livecodebench} while preserving class-level coding on ClassEval \citep{du2024classeval}. By contrast, matched RL on real human-authored APPS problems achieves higher accuracy on APPS and LiveCodeBench but degrades every other benchmark below the base model (Figure~\ref{fig:crossover}).

We also investigate what makes continuous self-training effective compared with reference-gated generation and unthresholded group-relative rewards. Dropping the reference-solution requirement expands the pool of active, mixed-reward training environments nearly threefold on identical proposals (Figure~\ref{fig:supply}). In addition, we find that unthresholded within-group range rewards in GRPO direct over forty percent of positive credit to outputs that fail to beat the baseline and degrade performance below the base model, whereas rewarding only strict improvements over the baseline resolves this failure and unlocks large gains on hidden optimization tasks (Figure~\ref{fig:feedback}).

\noindent\textbf{Our main contributions.}\nopagebreak
\begin{enumerate}[leftmargin=14pt, itemsep=1pt, topsep=2pt, parsep=0pt]
  \item We introduce \textbf{CREST}, a teacher-free, reference-solution-free framework for recursive self-improvement through self-generated, continuously scored optimization environments requiring no external document corpus.
  \item We develop \textbf{CREST-Frozen}, an instantiation of CREST with a frozen proposer that improves Qwen3-8B across external optimization, GPU kernel generation, and pass/fail coding benchmarks.
  \item We study task supply and reward design in this setting, showing that dropping reference solutions expands usable task supply and that rewarding only strict improvements over the baseline prevents performance degradation under unthresholded group-relative rewards.
\end{enumerate}

\FloatBarrier
\section{Related Work}
\label{sec:related}

Table~\ref{tab:related} summarizes how CREST combines five properties that prior RLVR and RSI methods satisfy only partially.

\begin{table}[!htbp]
  \centering
  \small
  \setlength{\tabcolsep}{7pt}
  \resizebox{\textwidth}{!}{\renewcommand{\arraystretch}{0.92}\begin{tabular}{lccccc}
    \toprule
    \textbf{Method} & \textbf{Self-Generated} & \textbf{No External} & \textbf{No Reference} & \textbf{Continuous} & \textbf{No Stronger} \\
                    & \textbf{Tasks}          & \textbf{Corpus}      & \textbf{Solution}     & \textbf{Opt.\ Obj.} & \textbf{Teacher}     \\
    \midrule
    AZR \citep{zhao2025absolute}                           & \cmark & \cmark & \xmark & \xmark & \cmark \\
    R-Zero \citep{rzero2025}                               & \cmark & \cmark & \xmark$^{1}$ & \xmark & \cmark \\
    RLVE \citep{zeng2025rlve}                              & \xmark & \xmark$^{2}$ & Mixed & \cmark & \cmark \\
    RiVER \citep{river2026}                                & \xmark & \xmark$^{2}$ & \cmark & \cmark & \cmark \\
    SPADE \citep{spade2026}                                & \cmark & \xmark$^{3}$ & Mixed & \cmark & \cmark \\
    AutoEnvScaling \citep{autoenvscaling2026}              & \cmark & \xmark$^{3}$ & \xmark & \xmark$^{4}$ & \xmark$^{5}$ \\
    \midrule
    \rowcolor{crestice}
    \textbf{\color{crestnavy}CREST} & \cmark & \cmark & \cmark & \cmark & \cmark \\
    \bottomrule
  \end{tabular}}
  \vspace{3pt}
  \caption{Structural comparison of verifiable RLVR and recursive self-improvement (RSI) frameworks (ordered chronologically). $^{1}$Uses solver majority-vote pseudo-labels. $^{2}$Fixed human-authored suites (400 engineered environments in RLVE; 12 AHC tasks in RiVER). $^{3}$Canonical runs ground in external corpora/suites (SPADE also tests a no-corpus ablation). $^{4}$Awards fractional \texttt{pytest} pass rate against a reference solution rather than an open-ended optimization objective. $^{5}$Uses frontier proposers or cold-starts its shared model on 600 frontier proposer trajectories.}
  \label{tab:related}
  \vspace{2pt}
\end{table}

\noindent\textbf{Self-generated tasks with reference or consensus labels.}
Recent RSI methods train models to author verifiable tasks, differing in how they establish ground truth. Absolute Zero (AZR; \citealp{zhao2025absolute}) executes self-authored Python programs to produce exact binary labels, R-Zero \citep{rzero2025} relies on majority-vote consensus across solver rollouts as a pseudo-reference label, and AutoEnvScaling \citep{autoenvscaling2026} validates generated environments with a full-reward reference solution (using frontier proposers for its headline results or cold-starting its shared model on 600 frontier proposer trajectories).

\noindent\textbf{End-to-end self-play environment design.}
SPADE \citep{spade2026} trains a single model to author and solve executable games, including continuous multi-turn tasks, but grounds its designer in 15,000-document pretraining corpora per setting and uses exact references in single-turn games. CREST pairs self-generated environments with continuous verification while requiring no external corpus, stronger teacher, or reference solution, starting only from 24 one-line domain cues and a feasible baseline $b_0$.

\noindent\textbf{Learning from continuous verifiable rewards.}
Standard RLVR typically relies on binary pass/fail verification over fixed human datasets in mathematics and programming \citep{shao2024deepseekmath,deepseek2025r1}. Continuous execution rewards offer denser supervision when optimal solutions are unknown. In heuristic design, CALM rewards strict improvements over the best heuristic in the prompt with $1+\Delta$ while penalizing ties and regressions \citep{calm2025}; CREST instead zeros non-improvements and isolates this baseline gate on self-authored optimization tasks. Closest to our optimization setting, RiVER ranks candidate solutions on 12 human-authored AtCoder Heuristic Contests and shows that training on continuous execution scores transfers to conventional coding benchmarks \citep{river2026}. Where RiVER takes human-authored problems and evaluators as fixed inputs, CREST has the model generate both automatically without requiring a reference solution.

\noindent\textbf{Generating optimization environments.}
Prior approaches to synthesizing optimization problems rely on external oracles or human artifacts to establish targets. OPT-Zero \citep{optzero2026} invokes an external mathematical solver to compute exact optimal values for verifying formulations, and RSI-Forge \citep{rsiforge2026} extracts executable benchmarks from published research papers to reproduce baseline scores with fixed model weights. In contrast, CREST uses a model-authored feasible baseline $b_0$ and deterministic verifier $V$ to measure verified improvement directly under $V$, enabling end-to-end weight updates without external solvers, published papers, or known optima.

\FloatBarrier
\section{The CREST Framework}
\label{sec:framework}

\begin{figure}[!htbp]
  \centering
  \includegraphics[width=0.93\textwidth]{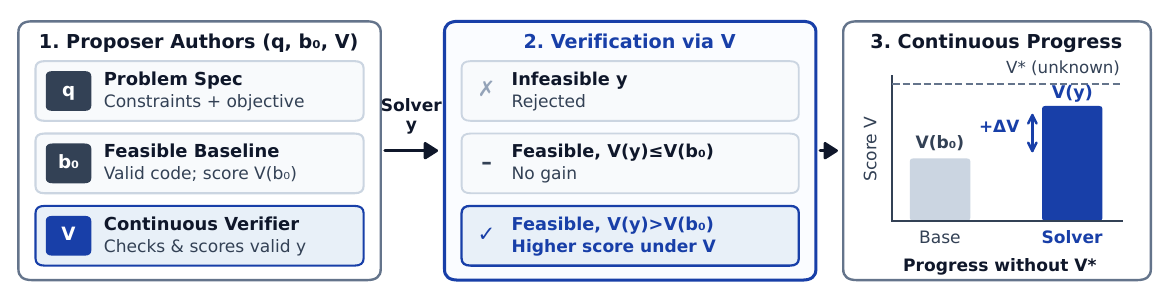}
  \vspace{1pt}
  \caption{The CREST framework. A proposer writes specification $q$, feasible baseline $b_0$, and continuous verifier $V$; candidate solvers $y$ are checked and scored against $V(b_0)$, yielding verifiable progress ($+\Delta V>0$) without knowing the optimum $V^*$, an external corpus, or a stronger teacher.}
  \label{fig:framework}
  \vspace{2pt}
\end{figure}

CREST is a framework for recursive self-improvement through self-generated optimization environments (Figure~\ref{fig:framework}). A language model plays two roles. As the \emph{proposer}, it creates an optimization problem and specifies how to measure progress. As the \emph{solver}, it learns through reinforcement learning to improve on a feasible starting solution. The proposer can therefore construct demanding training environments without having to demonstrate an improvement itself. CREST specifies what the proposer supplies and how the solver is evaluated, leaving open whether the proposer weights also update.

\subsection{Self-generated optimization environments}
Consider assigning jobs to identical machines so that all jobs finish as early as possible. A simple program can assign jobs to machines in turn. Given the duration of each job, the proposer can easily calculate when the last machine finishes, even if it cannot find a faster schedule. Formally, the proposer generates an environment $e = (q, b_0, V)$ with three components:
\begin{itemize}[leftmargin=12pt, itemsep=1pt, topsep=2pt, parsep=0pt]
  \item \textbf{Specification $q$.} A natural-language description of the inputs, the hard constraints a valid solution must satisfy, and the continuous objective to optimize.
  \item \textbf{Feasible baseline $b_0$.} Any program that produces a valid output for each input. Here $b_0$ is not an optimal answer key; it sets a concrete starting score $V(b_0)$ for the solver to surpass.
  \item \textbf{Executable continuous verifier $V$.} A deterministic program that generates problem instances from a seed, enforces feasibility constraints, and assigns a scalar score to each valid output.
\end{itemize}
In the scheduling example, the verifier checks that every job is assigned exactly once and computes the workload on the busiest machine. A separate question is whether the verifier faithfully implements the specification. A buggy verifier that overlooks missing jobs, for instance, could reward dropping work. Section~\ref{sec:crest_frozen} describes how we filter generated environments before training, and Section~\ref{sec:soundness} analyzes verifier soundness directly.

\subsection{Verifiable continuous improvement}
The solver receives the specification $q$ and a current baseline program $b$ (initially $b_0$) and proposes a candidate program $y$ without seeing the verifier code. Both programs execute on the same set of instances $X$. Writing $V(x, y(x))$ for the score on instance $x$ (oriented so higher is better), the mean score of a feasible candidate $y$ across $X$ is
\begin{equation}
  S_X(y) = \frac{1}{|X|} \sum_{x \in X} V(x, y(x)),
  \label{eq:mean_score}
\end{equation}
We write $V(y) \equiv S_X(y)$ when $X$ is clear; its improvement over the baseline is $g(y) = S_X(y) - S_X(b)$.

As shown in Figure~\ref{fig:framework}, verification separates candidates into three outcomes: infeasible outputs (rejected), feasible outputs with $g(y) \le \epsilon$ (no gain over baseline), and strict improvements with $g(y) > \epsilon$ (higher score under $V$, where $\epsilon \ge 0$ is a small numerical tolerance). Reward functions in CREST assign zero reward to infeasible outputs and non-improvements, and positive reward to strict improvements:
\begin{equation}
  r(y) =
  \begin{cases}
    f_e(g(y)) > 0 & \text{if } y \text{ is feasible and } g(y) > \epsilon, \\
    0             & \text{otherwise.}
  \end{cases}
  \label{eq:crest_reward}
\end{equation}
At round $t$, the solver policy $\pi_\theta$ trains via reinforcement learning to maximize expected reward over the round's distribution $\mathcal{D}_t$ of environments and baselines. The loop becomes recursive when solver outcomes shape subsequent rounds, either by promoting discovered improvements $y^*$ into stricter baselines ($b_{t+1} \leftarrow y^*$) or by updating the proposer itself.

\FloatBarrier
\section{CREST-Frozen and Experimental Setup}
\label{sec:crest_frozen}

\begin{figure}[!htbp]
  \centering
  \includegraphics[width=0.94\textwidth]{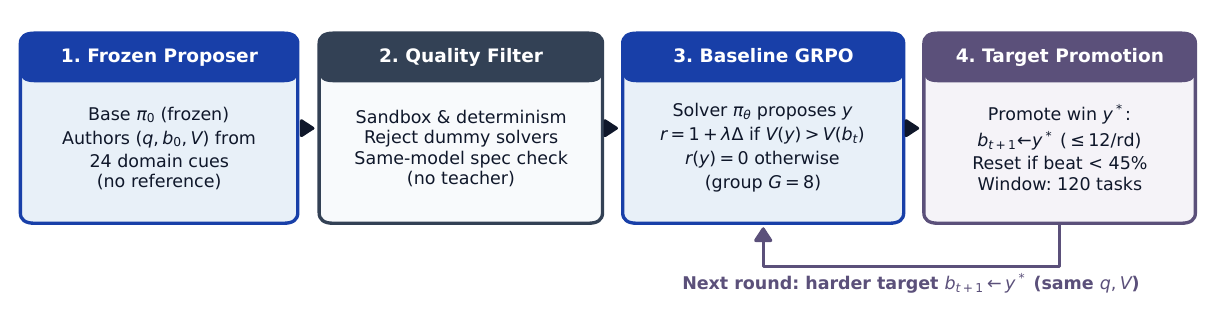}
  \vspace{1pt}
  \caption{CREST-Frozen pipeline. Frozen $\pi_0$ authors $(q,b_0,V)$ filtered by sandbox and same-model spec-scorer checks; solver $\pi_\theta$ trains via baseline-anchored GRPO and promotes verified winners into stricter incumbents.}
  \label{fig:pipeline}
  \vspace{2pt}
\end{figure}

\textbf{CREST-Frozen} is our first instantiation of CREST (Figure~\ref{fig:pipeline}). We initialize both the proposer and the solver from the same pretrained checkpoint ($\pi_0$) and update only the solver ($\pi_\theta$), while the solver's own verified discoveries become stricter targets in later rounds. We keep the proposer frozen ($\pi_\phi = \pi_0$) because updating it via supervised fine-tuning on successful tasks raises authoring yield but collapses generation diversity from 13 to 8 themes, concentrating 66\% of environments in three templates (Appendix~\ref{app:extended}). Training a corpus-free proposer without diversity collapse remains an important open problem in RSI (Section~\ref{sec:discussion}).

\subsection{Environment authoring and teacher-free filtering}
In each round, we request 120 environment proposals across 24 brief, one-line domain topic cues (e.g., scheduling, routing, resource allocation; listed verbatim in Appendix~\ref{app:impl}). These cues contain zero code, tasks, or external documents. Each raw proposal $(q, b_0, V)$ passes two teacher-free filters before entering training:
\begin{enumerate}[leftmargin=14pt, itemsep=1pt, topsep=2pt, parsep=0pt]
  \item \textbf{Sandbox and determinism checks.} We compile both $b_0$ and $V$, block unsafe I/O imports, execute $b_0$ twice on generated instances to confirm finite deterministic scores, and run six degenerate dummy solvers (e.g., returning \texttt{None}, empty lists, or constants) to reject verifiers that accept trivial outputs above $b_0$.
  \item \textbf{Same-model spec-scorer quality filter.} A verifier can run deterministically while flipping the optimization sign or omitting a stated constraint. Using the exact same frozen base model ($\pi_0$, adding only 3.4\,s or 2.5\% of generation time), we check at temperature 0 whether $V$'s scoring direction, hard constraints, and objective formula match $q$. Failed proposals get one repair attempt (temperature $0.6$); proposals passing all checks enter the training pool (with a fallback retaining up to four sandbox-valid tasks if zero pass in a round; Appendix~\ref{app:impl}).
\end{enumerate}

\subsection{Baseline-anchored GRPO and target promotion}
Because objective scales vary widely across generated problems, CREST-Frozen normalizes each positive gain relative to the baseline magnitude, $\Delta(y) = \mathrm{clip}\!\left(g(y) / \max(10^{-4}, |S_X(b)|),\, 0,\, 1\right)$. Instantiating Eq.~\eqref{eq:crest_reward} with $\epsilon = 10^{-6}$, a feasible candidate strictly beating the current baseline $b$ receives
\begin{equation}
  r(y) = 1 + \lambda \Delta(y), \qquad \lambda = 3,
  \label{eq:frozen_reward}
\end{equation}
weighting large verified gains up to four times a marginal beat (contrasted with binary $\lambda = 0$ feedback in Section~\ref{sec:results} and a $\lambda \in \{0,1,3,5\}$ sweep in Appendix~\ref{app:extended}); infeasible candidates and feasible candidates with $g(y) \le 10^{-6}$ receive $r(y) = 0$. We optimize $\pi_\theta$ in full bfloat16 using Group Relative Policy Optimization (GRPO; \citealp{shao2024deepseekmath}) with group size $G = 8$.

Before each round's update, the solver samples eight candidate programs per task to drive two simple curriculum controls (full loop in Appendix~\ref{app:impl}):
\begin{itemize}[leftmargin=12pt, itemsep=1pt, topsep=2pt, parsep=0pt]
  \item \textbf{Surprise-weighted replay.} Beaten tasks are ranked by $(\text{best} - \text{mean normalized gain}) \times \text{winner mean token NLL}$ (capped at 5), and the top half is upsampled $2\times$ in the rolling training window (Appendix~\ref{app:impl}).
  \item \textbf{Target promotion and difficulty guard.} Whenever the solver beats at least 45\% of active baselines, we promote up to 12 verified winners into stricter next-round targets ($b_{t+1} \leftarrow y^*$) while keeping $q$ and $V$ fixed within a 120-task rolling window; if the beat rate drops below 45\%, promotion pauses and the queue resets so targets do not overshoot the solver.
\end{itemize}

\subsection{Experimental setup}
\begin{itemize}[leftmargin=12pt, itemsep=1pt, topsep=2pt, parsep=0pt]
  \item \textbf{Primary training recipe.} We train Qwen3-8B \citep{qwen3} for 30 rounds (35 GRPO steps per round; 1,050 total updates) across eight independent seeds, with cross-model reward checks on Qwen2.5-Coder-7B-Instruct and Qwen3-4B (Section~\ref{sec:credit}, Appendix~\ref{app:reward}).
  \item \textbf{Human-authored and stronger-model comparators.} To test self-generated continuous optimization against real human supervision under an identical 1,050-step GRPO budget, we train \textbf{Human-Authored RL} on 1,200 vetted APPS-Hard coding problems. We also evaluate pretrained Qwen3-Coder-30B-A3B-Instruct (30.5B total / 3.3B active MoE) as a canonically stronger same-family coding model.
  \item \textbf{Self-training controls.} Four compute-matched ablations isolate our design choices: CREST-Static (trained offline on a fixed 273-task pool without online generation or promotion), No-Promotion, Reference-Gated (requiring the proposer to author a passing reference solution that beats $b_0$), and Same-Task Binary ($\lambda = 0$).
  \item \textbf{External optimization benchmarks.} \textbf{AlgoTune} (32 scientific and combinatorial Python runtime-optimization tasks; \citealp{algotune2025}; $n=8$ runs) and \textbf{ALE-Bench} (9 selected public AtCoder Heuristic Contests (5 public-lite cases each); \citealp{alebench2025}; $n=2$ runs).
  \item \textbf{Cross-domain transfer benchmarks.} \textbf{KernelBench-40} (valid GPU CUDA kernel generation; \citealp{kernelbench2025}; $n=2$ runs), \textbf{APPS-100} and \textbf{LiveCodeBench-80} (180 discrete pass/fail competitive coding problems; \citealp{hendrycks2021apps,jain2024livecodebench}; $n=8$ runs), and \textbf{ClassEval} (100 class-level Python OOP tasks; \citealp{du2024classeval}; $n=2$ runs). External protocols use 32 runnable AlgoTune tasks (custom floored geometric-mean speedup), 40 KernelBench tasks (20 Level-1 and 20 Level-2), 9 selected ALE-Bench contests, and custom disjoint APPS-100 / LiveCodeBench-80 retained-case splits; exact AlgoTune/KernelBench task lists, training prompts, split details, and decoding caps appear in Appendix~\ref{app:impl}.
\end{itemize}

\FloatBarrier
\section{Experimental Results}
\label{sec:results}

We organize our evaluation around three questions. First, how broadly do skills learned on self-generated pure-Python optimization tasks transfer across external benchmarks compared with human-authored coding RL and self-training controls (Section~\ref{sec:transfer})? Second, does dropping reference solutions expand usable training supply (Section~\ref{sec:supply})? Third, how should continuous verifier scores be converted into GRPO credit (Section~\ref{sec:credit})?

\subsection{Self-generated optimization transfers broadly beyond its domain}
\label{sec:transfer}

Table~\ref{tab:main} compares CREST-Frozen on Qwen3-8B against the untrained base model, pretrained Qwen3-Coder-30B-A3B-Instruct, matched-budget RL on 1,200 real human-authored APPS problems, and four compute-matched self-training controls.

\begin{table}[!htbp]
  \centering
  \scriptsize
  \setlength{\tabcolsep}{4.2pt}
  \resizebox{\textwidth}{!}{\renewcommand{\arraystretch}{0.92}\begin{tabular}{lccccccc}
    \toprule
    \textbf{Method ($n$: Opt/Code \,/\, Ext)} & \textbf{AlgoTune} & \textbf{AlgoTune} & \textbf{KernelBench} & \textbf{ALE-Bench} & \textbf{APPS-100} & \textbf{LCB-80} & \textbf{ClassEval} \\
                                              & \textbf{Greedy}   & \textbf{Best-of-4} & \textbf{Valid CUDA}  & \textbf{Best-of-8} & \textbf{Pass@1}   & \textbf{Pass@1} & \textbf{Pass@1}   \\
    \midrule
    Base Qwen3-8B (5$\times$ / 1$\times$)            & 1.095$\pm$.001$\times$ & 1.185$\pm$.008$\times$ & 15.0\% & 0.20 & 15.0\% & 21.2\% & 29.0\% \\
    Base Qwen3-Coder-30B-A3B$^*$ (5$\times$ / 1$\times$) & 1.138$\pm$.009$\times$ & 1.174$\pm$.015$\times$ & \textbf{52.5\%} & \textbf{0.30} & 19.0\% & \textbf{40.0\%} & \textbf{38.0\%} \\
    Human-Authored RL (APPS, $n$=4/1)                & 1.084$\pm$.006$\times$ & 1.131$\pm$.018$\times$ & 2.5\% & 0.07 & \textbf{26.5$\pm$0.9\%} & 36.6$\pm$2.6\% & 26.0\% \\
    \rowcolor{crestice}
    \textbf{CREST-Frozen (Qwen3-8B, $n$=8/2)}        & \textbf{1.186$\pm$.020$\times$} & \textbf{1.295$\pm$.029$\times$} & 48.8$\pm$3.8\% & 0.23$\pm$.10 & 21.6$\pm$0.9\% & 29.7$\pm$1.2\% & 30.0$\pm$0.0\% \\
    \midrule
    \multicolumn{8}{l}{\emph{Compute-Matched Self-Training Controls on Qwen3-8B (1,050 GRPO steps; AlgoTune pairwise gaps within seed variance)}} \\
    \midrule
    CREST-Static (273-task pool, $n$=8/2)            & 1.189$\pm$.023$\times$ & 1.266$\pm$.026$\times$ & 41.2$\pm$1.2\% & 0.65$\pm$.06 & 22.4$\pm$1.2\% & 29.8$\pm$1.8\% & 28.5$\pm$1.5\% \\
    Online No-Promotion ($n$=8)                      & 1.158$\pm$.027$\times$ & 1.241$\pm$.038$\times$ & --- & --- & 21.0$\pm$0.6\% & 30.3$\pm$1.4\% & --- \\
    Reference-Gated Static ($n$=8/2$^\dagger$)       & 1.169$\pm$.029$\times$ & 1.252$\pm$.029$\times$ & 40.0$\pm$5.0\% & 0.43$\pm$.14 & 18.4$\pm$0.6\% & 30.6$\pm$1.3\% & 26.5$\pm$0.5\% \\
    Same-Task Binary ($\lambda$=0, $n$=4)            & 1.166$\pm$.032$\times$ & 1.237$\pm$.034$\times$ & --- & --- & 21.8$\pm$1.3\% & 32.8$\pm$3.7\% & --- \\
    \bottomrule
  \end{tabular}}
  \vspace{3pt}
  \caption{External benchmark performance after 30 rounds (1,050 GRPO steps; mean $\pm$ SE; $n$ shown as Opt/Code runs vs.\ external KernelBench/ALE/ClassEval runs). Upper block: primary comparators (bold denotes best in upper block). Lower block: compute-matched self-training controls on Qwen3-8B. $^*$30.5B-total / 3.3B-active MoE; $^\dagger$KernelBench/ALE/ClassEval evaluated at R16 ($n=2$); --- not evaluated on external GPU/ALE/ClassEval suite.}
  \label{tab:main}
  \vspace{2pt}
\end{table}

\noindent\textbf{Gains over the base model.}
Training solely on self-authored pure-Python optimization tasks improves Qwen3-8B across four external benchmarks and preserves performance on two (Table~\ref{tab:main}, Figure~\ref{fig:hero}). On AlgoTune, CREST-Frozen raises both greedy and best-of-four speedups consistently across eight independent runs (7/8 seeds above Base on Bo4); qualitative inspection confirms genuine algorithmic changes, such as replacing complex eigendecomposition and dense diagonal multiplication on \texttt{psd\_cone\_projection} with symmetric \texttt{eigh} and active-subspace broadcasting (1.26$\times$--1.98$\times$ across 6/8 primary greedy runs; Appendix~\ref{app:soundness}). On KernelBench-40, numerically correct GPU module generation (requiring compilation and numerical agreement with PyTorch references) more than triples (3.3$\times$ greedy), while floored geometric speedup moves only from 1.000$\times$ to 1.004$\times$ (matching Base 30B-A3B at 1.004$\times$; Appendix~\ref{app:extended}). Gains also transfer to discrete pass/fail coding, lifting combined APPS-100 ($+$6.6\,pp) and LiveCodeBench-80 ($+$8.5\,pp) accuracy by $+$7.4 percentage points (8/8 runs beat Base, exact sign-flip $p=0.0078$, with gains persisting in Thinking mode; Appendix~\ref{app:extended}), while unlocking greedy feasibility on ALE-Bench (0.00 to 0.10, with best-of-eight $0.23\pm 0.10$ near parity with Base 0.20) and preserving ClassEval.

\noindent\textbf{Comparison with a larger coding model.}
Pretrained Qwen3-Coder-30B-A3B-Instruct starts ahead of Base Qwen3-8B across six of seven columns in Table~\ref{tab:main}. After self-training, CREST-Frozen outperforms this larger model on three of seven columns (AlgoTune greedy, AlgoTune best-of-four, and APPS-100 at 21.6\% vs.\ 19.0\%) and closes 90\% of its CUDA validity gap, while the 30B model remains stronger on the other four columns.

\begin{figure}[!htbp]
  \centering
  \includegraphics[width=0.93\textwidth]{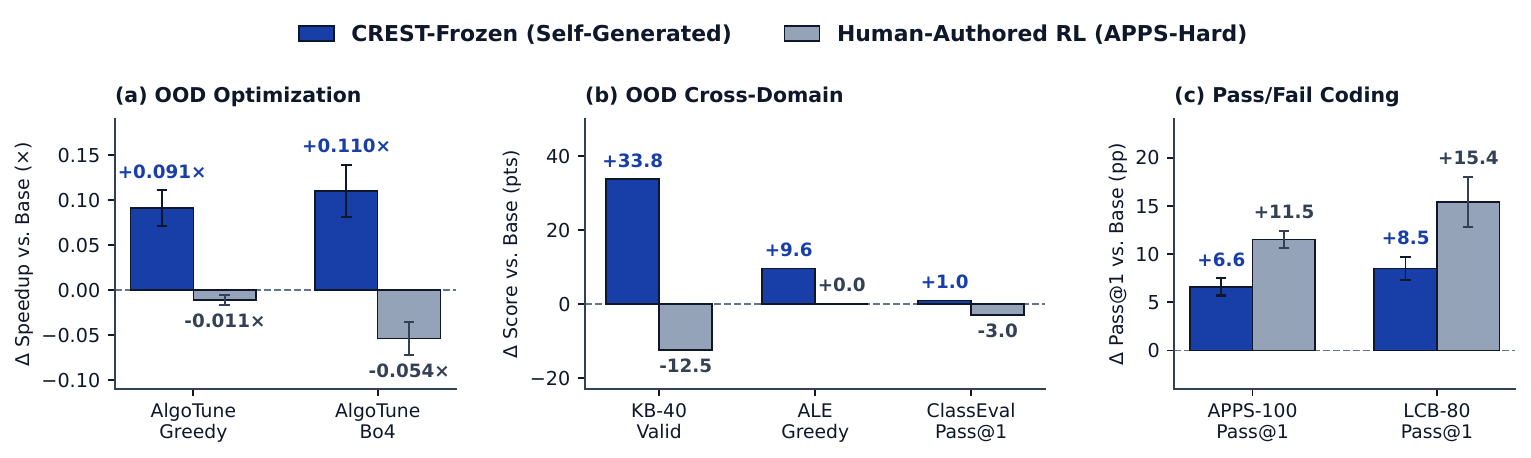}
  \vspace{1pt}
  \caption{Change relative to Base Qwen3-8B ($\Delta$). Matched RL on 1,200 human APPS problems improves only APPS/LCB while degrading AlgoTune, KernelBench-40, ClassEval, and ALE-Bench Bo8 (0.20 to 0.07; ALE greedy remains at the 0.00 floor).}
  \label{fig:crossover}
  \vspace{2pt}
\end{figure}

\noindent\textbf{Breadth vs.\ specialization against human-authored RL.}
Figure~\ref{fig:crossover} contrasts CREST-Frozen against matched-budget Human-Authored RL on 1,200 real APPS-Hard problems ($n=4$ runs on AlgoTune/APPS/LCB; $n=1$ on KB/ALE/CE). Human-Authored RL differs simultaneously in task provenance, domain, I/O format (\texttt{stdin/stdout}), and binary pass/fail reward; it achieves higher accuracy on APPS-100 and LiveCodeBench-80. However, it degrades below the base model on every other benchmark, most sharply on KernelBench-40, where valid CUDA generation drops to 1/40 tasks as outputs over-specialize toward competitive-coding templates. CREST-Frozen captures roughly 56\% of that coding gain without trading away any other capability.

\noindent\textbf{Compute-matched self-training controls.}
The lower block of Table~\ref{tab:main} surfaces all four self-training controls on Qwen3-8B. On AlgoTune best-of-four, CREST-Frozen (1.295$\times$) numerically leads CREST-Static on a fixed 273-task pool (1.266$\times$; 1.189$\times$ greedy), Reference-Gated Static (1.252$\times$), Online No-Promotion (1.241$\times$), and Same-Task Binary $\lambda=0$ (1.237$\times$), while all five arms show comparable pass/fail coding transfer (23.8\%--26.7\% combined) and CREST-Static scores higher on ALE-Bench ($0.65\pm 0.06$, $n=2$). On AlgoTune, pairwise differences among these self-training controls ($n=8$, except $\lambda=0$ with $n=4$; Reference-Gated external KB/ALE/CE evaluated at R16) remain within seed variance (paired $p>0.25$ across $n=8$ controls; exact sign-flip $p=0.125$ with 4/4 paired seed wins over $\lambda=0$), while CREST-Frozen separates from Reference-Gated Static on APPS-100 (21.6\% vs.\ 18.4\%). Because static, reference-gated, and binary controls all transfer competitively, we attribute the core lift to baseline-anchored optimization self-training rather than claiming statistically decisive downstream superiority for online promotion, raw supply alone, or $\lambda=3$ (R0--R30 checkpoints appear in Appendix~\ref{app:extended} and a 62-task disjoint AlgoTune check in Appendix~\ref{app:reward}).

\subsection{Dropping reference solutions expands usable training supply}
\label{sec:supply}

\begin{figure}[!htbp]
  \centering
  \includegraphics[width=0.72\textwidth]{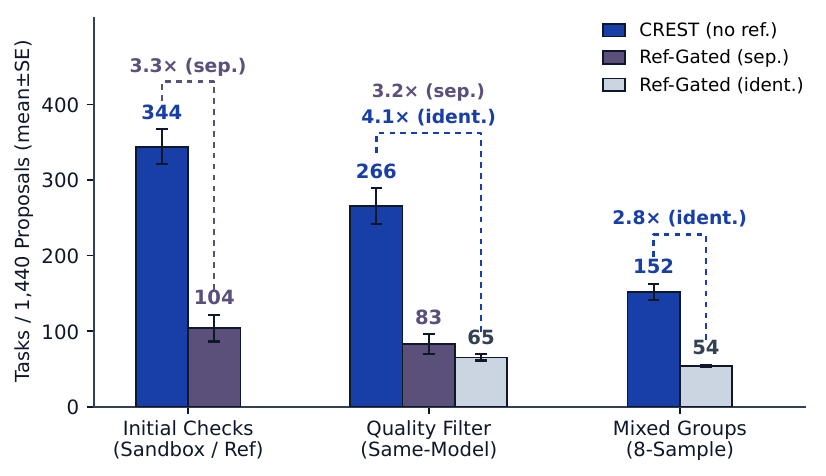}
  \vspace{1pt}
  \caption{Dropping reference solutions expands supply (mean $\pm$ SE, $n=3$ seeds, 1,440 proposals each). Stage~1 compares against a separate 4-section prompt (3.3$\times$); Stages~2--3 compare on identical proposals (4.1$\times$ filtered, 2.8$\times$ mixed; 3.2$\times$ vs.\ separate prompt at Stage~2).}
  \label{fig:supply}
  \vspace{2pt}
\end{figure}

Figure~\ref{fig:supply} isolates the authoring bottleneck created by requiring an 8B proposer to write an improving reference solution alongside each generated environment.

On identical proposals, requiring a passing reference discards over three-quarters of quality-filtered environments (266 vs.\ 65, 4.1$\times$) and nearly two-thirds of the environments that yield a mixed win/loss learning signal in an eight-sample screen, leaving CREST with 2.8$\times$ as many active training tasks (152 vs.\ 54; Figure~\ref{fig:supply}). A separate reference-gated prompt shows a similar drop at Stage~2 (3.2$\times$ fewer tasks). Although a smaller fraction of reference-free environments yield mixed outcomes (57\% vs.\ 83\%), total active supply is nearly triple, and the same-model quality filter adds only 3.4\,s (2.5\% of generation time). As Table~\ref{tab:main} shows, downstream training on the smaller Reference-Gated Static pool still transfers strongly (1.252$\times$ AlgoTune Bo4, within seed variance of CREST-Frozen), so the decisive advantage established here is environment supply rather than per-step sample efficiency. Section~\ref{sec:soundness} quantifies the accompanying verifier-quality trade-off.

\subsection{Positive credit must be anchored to the baseline}
\label{sec:credit}

Supplying a feasible baseline $b_0$ enables reference-free verification, but exposes a sharp credit-assignment failure under group-relative range rewards. To isolate this mechanism cleanly without promotion confounds, we compare matched range-normalized rewards on a dual-verified hidden continuous optimization suite of 160 tasks consisting of 120 main tasks (12 combinatorial families $\times$ 10 variants) and 40 tasks from 4 unseen families (normalized score 0--100), across $n=8$ contemporaneous paired blocks (8 rounds, promotion disabled).

\begin{figure}[!htbp]
  \centering
  \includegraphics[width=0.92\textwidth]{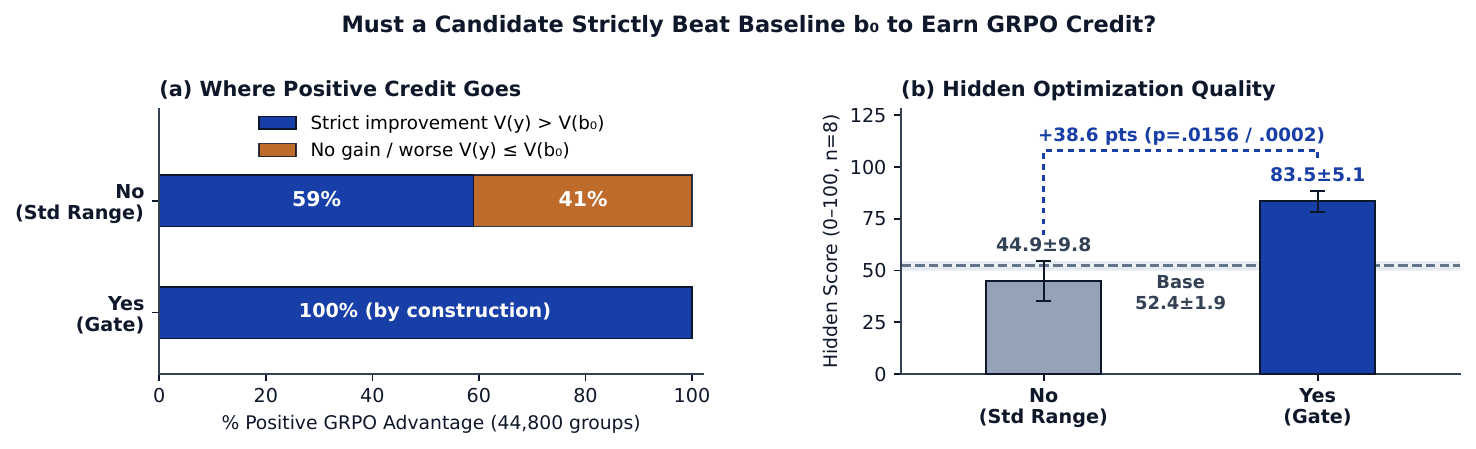}
  \vspace{1pt}
  \caption{Baseline-anchored credit ablation under matched range rewards on 120 hidden tasks (Qwen3-8B, mean $\pm$ SE, $n=8$ paired blocks). (a) Unthresholded range (No) gives 41\% of positive advantage to non-improvements; gating (Yes) gives 100\% by construction. (b) Gating lifts score by $+$38.6\,pts (sign-flip $p=0.0156$, bootstrap $p=0.0002$; $+$31.1\,pts over Base across 8/8 blocks).}
  \label{fig:feedback}
  \vspace{2pt}
\end{figure}

Under unthresholded within-group range rewards (Figure~\ref{fig:feedback}, ``No''), GRPO rewards the best candidate even in a failing group: across 44,800 training groups, 41\% of positive advantage went to outputs that merely echoed, tied, or regressed below $b_0$ because they outscored invalid rollouts. This teaches the policy to play it safe rather than optimize, leaving it numerically below the untrained base model (44.9 vs.\ 52.4; with full collapse on Qwen2.5-Coder-7B, 46.6 to 10.5). Simply gating positive credit on $V(y) > V(b_0)$ (``Yes'') reverses this failure and lifts hidden optimization quality to 83.5 (exact block sign-flip $p=0.0156$; two-way bootstrap $p=0.0002$; $+$47.4\,pts across 8/8 blocks on the 40 unseen-family tasks).

\noindent\textbf{Reward shape and cross-model checks.}
In a companion 10-block comparison on the same hidden suite (Table~\ref{tab:app_reward}, Appendix~\ref{app:reward}), CREST-Frozen's default graded rule $r(y) = 1 + 3\Delta(y)$ (82.1) and Same-Task Binary feedback $\lambda=0$ (82.1) perform comparably to winner-only range scaling (83.5 in the 8-block study), showing that baseline gating, rather than the exact reward curve above $b_0$, accounts for the gain. Across other backbones on the same hidden suite (Appendix~\ref{app:reward}), baseline anchoring prevents severe range collapse on Qwen2.5-Coder-7B-Instruct (44.3 vs.\ 10.5 for unthresholded range, $+$33.8\,pts, $p=0.0073$, matching Base at 46.6) and yields a directional gain on Qwen3-4B (68.9 vs.\ 53.8 Base, $+$15.1\,pts, $p=0.055$). At this 8-round horizon, gated and ungated rewards tie on a disjoint 62-task external AlgoTune split (1.318$\times$ vs.\ 1.331$\times$ Bo4, $p=0.84$); Appendix~\ref{app:reward} gives full per-arm comparisons including uniform peer ranking.

\FloatBarrier
\section{Verifier Soundness and Generalization}
\label{sec:soundness}

Execution validity alone does not guarantee that a self-generated verifier faithfully implements its specification. We therefore audit execution generalization, specification soundness, and verifier-quality sensitivity separately (per-check breakdowns, manual judge calibration, and worked examples appear in Appendix~\ref{app:soundness}).

\noindent\textbf{Generalization beyond training inputs.}
Re-executing 544 winning solver programs collected across our CREST-Frozen training runs on five unseen test instances shows that 81.3\% still strictly beat their starting baselines under the original verifier. Across the 516 programs whose input schema supports doubling the input size, 83.9\% still beat their baselines at 2$\times$ scale. Most discoveries therefore generalize beyond their training instances rather than memorizing fixed inputs, though re-execution under the same verifier does not by itself establish that the scoring rule is faithful.

\noindent\textbf{Specification faithfulness and reward precision.}
A larger same-family model (Qwen3-Coder-30B-A3B-Instruct, calibrated on a stratified 20-task manual audit of 10 passed and 10 flagged tasks with 85\% human agreement, $\kappa=0.70$; Appendix~\ref{app:soundness}) audited 100 environments from CREST-Static and 100 from Reference-Gated Static. Under strict checks of scoring direction, hard constraints, and objective formula, 40\% of reference-free environments passed all three checks (60\% failed at least one), compared with 61\% for Reference-Gated Static. Combining these pass rates with the Stage-2 authoring yields in Section~\ref{sec:supply}, dropping the reference requirement still produces an estimated 2.67$\times$ as many strictly sound environments per proposal on identical proposals (95\% CI $[1.96\times, 3.52\times]$), or 2.11$\times$ against the separate reference-gated prompt ($[1.53\times, 2.89\times]$). To estimate the absolute precision of CREST-Frozen's rewards directly, the same judge conducted a standalone blinded audit of 100 rewarded winning programs: 58 were classified as legitimate algorithmic upgrades (such as local search, simulated annealing, or pruning) and 42 were flagged for potential edge-case bugs or missing constraints. Although conservative judge flags mean this rate is not a confirmed exploitation rate, a 60\% strict verifier mismatch rate and 42\% flagged-win rate identify a concrete soundness bottleneck for scaling same-model verification.

\noindent\textbf{Effect of stricter verification on learning.}
In a teacher-free 12-round ablation across three paired blocks (Appendix~\ref{app:soundness}), a smaller pool filtered by stricter automated checks ($\sim$85 tasks) solved 96.7/120 hidden optimization tasks on average, 13 more than an equal-size random subset of standard tasks (83.7) and ahead of the roughly 3$\times$ larger standard pool (86.3) in all three blocks, while pass/fail coding transfer stayed flat across arms. With only three paired blocks, this finding is directional rather than conclusive, suggesting that verifier quality can matter more than raw task volume for structured optimization.

\FloatBarrier
\section{Discussion}
\label{sec:discussion}

In this work, we introduced CREST, a teacher-free and reference-solution-free framework for self-training language models through self-generated continuous optimization environments without an external document corpus. Our frozen-proposer instantiation, CREST-Frozen, enables a model to improve across external runtime optimization, valid GPU kernel generation, and discrete pass/fail programming while unlocking greedy feasibility on heuristic contests, without the out-of-distribution drop observed under matched human-authored coding RL. Two controlled findings stand out. Removing the reference-solution requirement substantially expands active mixed-reward task supply on identical proposals, and gating GRPO credit on strict improvements over the baseline prevents the degradation caused by rewarding non-improvements under unthresholded group-relative rewards. Our findings remain bounded to a single primary backbone in single-turn pure-Python CPU sandboxes, our online-promotion, static-pool, reference-gated, and binary controls perform comparably on external runtime optimization, GPU kernel gains reflect validity at parity speedup, and same-model filtering leaves substantial residual specification--verifier mismatch (Section~\ref{sec:soundness}).

Two open directions follow directly from these limits. The first is learning a \emph{non-collapsing, corpus-free proposer}. Updating our proposer directly via supervised fine-tuning raised authoring yield but collapsed task diversity into a small set of recurring templates (Appendix~\ref{app:extended}); co-evolving a diverse proposer that steadily increases task complexity without relying on external corpora or privileged hints remains a central open problem for recursive self-improvement. The second is stronger automated verification across wider execution domains. Integrating property-based test synthesis or symbolic constraint checks could reduce residual verifier defects (as suggested by the directional clean-verifier ablation in Section~\ref{sec:soundness}), while extending CREST beyond single-turn CPU Python to multi-turn repositories, native GPU profilers, and additional model families would test broader generality.

\section*{Impact Statement}
This work studies methods that allow language models to construct and verify their own optimization training environments without external supervision. Positive impacts include reducing the cost of post-training data creation and improving code optimization and algorithmic efficiency. Potential risks mirror those of general code-generation and self-training systems, including unintended reward hacking when generated verifiers omit constraints; all training and evaluation execute strictly inside isolated CPU/GPU sandboxes with no external network access.

\bibliography{references}

\begin{thebibliography}{18}
\providecommand{\natexlab}[1]{#1}
\providecommand{\url}[1]{\texttt{#1}}
\expandafter\ifx\csname urlstyle\endcsname\relax
  \providecommand{\doi}[1]{doi: #1}\else
  \providecommand{\doi}{doi: \begingroup \urlstyle{rm}\Url}\fi

\bibitem[{DeepSeek-AI} et~al.(2025){DeepSeek-AI}, Guo, Yang, Zhang, Song, Wang,
  et~al.]{deepseek2025r1}
{DeepSeek-AI}, Daya Guo, Dejian Yang, Haowei Zhang, Junxiao Song, Peiyi Wang,
  et~al.
\newblock {DeepSeek-R1}: Incentivizing reasoning capability in {LLMs} via
  reinforcement learning.
\newblock \emph{arXiv preprint arXiv:2501.12948}, 2025.

\bibitem[Du et~al.(2024)Du, Liu, Wang, Wang, Liu, Chen, Feng, Sha, Peng, and
  Lou]{du2024classeval}
Xueying Du, Mingwei Liu, Kaixin Wang, Hanlin Wang, Junwei Liu, Yixuan Chen,
  Jiayi Feng, Chaofeng Sha, Xin Peng, and Yiling Lou.
\newblock Evaluating large language models in class-level code generation.
\newblock In \emph{International Conference on Software Engineering (ICSE)},
  2024.

\bibitem[Hendrycks et~al.(2021)Hendrycks, Basart, Kadavath, Mazeika, Arora,
  Guo, Burns, Puranik, He, Song, and Steinhardt]{hendrycks2021apps}
Dan Hendrycks, Steven Basart, Saurav Kadavath, Mantas Mazeika, Akul Arora,
  Ethan Guo, Collin Burns, Samir Puranik, Horace He, Dawn Song, and Jacob
  Steinhardt.
\newblock Measuring coding challenge competence with {APPS}.
\newblock In \emph{Proceedings of the Neural Information Processing Systems
  Track on Datasets and Benchmarks}, 2021.

\bibitem[Huang et~al.(2025{\natexlab{a}})]{rzero2025}
Chengsong Huang et~al.
\newblock {R-Zero}: Self-evolving reasoning {LLM} from zero data.
\newblock \emph{arXiv preprint arXiv:2508.05004}, 2025{\natexlab{a}}.

\bibitem[Huang et~al.(2025{\natexlab{b}})Huang, Wu, Wu, Wang, and
  Lee]{calm2025}
Ziyao Huang, Weiwei Wu, Kui Wu, Jianping Wang, and Wei-Bin Lee.
\newblock {CALM}: Co-evolution of algorithms and language model for automatic
  heuristic design.
\newblock \emph{arXiv preprint arXiv:2505.12285}, 2025{\natexlab{b}}.

\bibitem[Imajuku et~al.(2025)Imajuku, Horie, Iwata, Aoki, Takahashi, and
  Akiba]{alebench2025}
Yuki Imajuku, Kohki Horie, Yoichi Iwata, Kensho Aoki, Naohiro Takahashi, and
  Takuya Akiba.
\newblock {ALE-Bench}: A benchmark for long-horizon objective-driven algorithm
  engineering.
\newblock \emph{arXiv preprint arXiv:2506.09050}, 2025.

\bibitem[Jain et~al.(2024)Jain, Han, Gu, Li, Yan, Zhang, Wang, Solar-Lezama,
  Sen, and Stoica]{jain2024livecodebench}
Naman Jain, King Han, Alex Gu, Wen-Ding Li, Fanjia Yan, Tianjun Zhang, Sida
  Wang, Armando Solar-Lezama, Koushik Sen, and Ion Stoica.
\newblock {LiveCodeBench}: Holistic and contamination free evaluation of large
  language models for code.
\newblock \emph{arXiv preprint arXiv:2403.07974}, 2024.

\bibitem[Jiang et~al.(2026)Jiang, Wu, Zhou, Xu, Nuijten, and
  Zhang]{optzero2026}
Xia Jiang, Yaoxin Wu, Chenyu Zhou, Mengzhu Xu, Wim P.~M. Nuijten, and Yingqian
  Zhang.
\newblock {OPT-Zero}: Data-free fine-tuning of language models for optimization
  modeling.
\newblock \emph{arXiv preprint arXiv:2609.34205}, 2026.

\bibitem[Lin et~al.(2026)Lin, Gao, Kuang, Huang, Zhou, Liang,
  et~al.]{river2026}
Yingyu Lin, Qiyue Gao, Nikki~Lijing Kuang, Xunpeng Huang, Kun Zhou, Tongtong
  Liang, et~al.
\newblock Reinforcement learning without ground-truth solutions can improve
  {LLMs}.
\newblock \emph{arXiv preprint arXiv:2606.27369}, 2026.

\bibitem[Liu et~al.(2026)Liu, Yu, Jiang, Qu, Zhao, Liu, et~al.]{spade2026}
Bo~Liu, Simon Yu, Yiding Jiang, Ao~Qu, Andrew Zhao, Zichen Liu, et~al.
\newblock {SPADE}: Self-play in adaptive synthetic executable environments.
\newblock \emph{arXiv preprint arXiv:2608.19197}, 2026.

\bibitem[Ouyang et~al.(2025)Ouyang, Guo, Arora, Zhang, Hu, R{\'e}, and
  Mirhoseini]{kernelbench2025}
Anne Ouyang, Simon Guo, Simran Arora, Alex~L. Zhang, William Hu, Christopher
  R{\'e}, and Azalia Mirhoseini.
\newblock {KernelBench}: Can {LLMs} write efficient {GPU} kernels?
\newblock \emph{arXiv preprint arXiv:2502.10517}, 2025.

\bibitem[Press et~al.(2025)Press, Amos, Zhao, Wu, Ainsworth, Krupke,
  et~al.]{algotune2025}
Ori Press, Brandon Amos, Haoyu Zhao, Yikai Wu, Samuel~K. Ainsworth, Dominik
  Krupke, et~al.
\newblock {AlgoTune}: Can language models speed up general-purpose numerical
  programs?
\newblock \emph{arXiv preprint arXiv:2507.15887}, 2025.

\bibitem[Shao et~al.(2024)Shao, Wang, Zhu, Xu, Song, Bi, Zhang, Zhang, Li, Wu,
  and Guo]{shao2024deepseekmath}
Zhihong Shao, Peiyi Wang, Qihao Zhu, Runxin Xu, Junxiao Song, Xiao Bi, Haowei
  Zhang, Mingchuan Zhang, Y.~K. Li, Y.~Wu, and Daya Guo.
\newblock {DeepSeekMath}: Pushing the limits of mathematical reasoning in open
  language models.
\newblock \emph{arXiv preprint arXiv:2402.03300}, 2024.

\bibitem[Wang et~al.(2026)Wang, Yi, Herrlein, Mahmoud, Gosai, Hua,
  et~al.]{rsiforge2026}
Renxiong Wang, Darvin Yi, Abril Herrlein, Anas Mahmoud, Advait Gosai, Lisiman
  Hua, et~al.
\newblock {RSI-Forge}: From research papers to environments for recursive
  self-improvement.
\newblock \emph{arXiv preprint arXiv:2610.09426}, 2026.

\bibitem[Yang et~al.(2025)Yang, Li, Yang, Zhang, Hui, Zheng, et~al.]{qwen3}
An~Yang, Anfeng Li, Baosong Yang, Beichen Zhang, Binyuan Hui, Bo~Zheng, et~al.
\newblock {Qwen3} technical report.
\newblock \emph{arXiv preprint arXiv:2505.09388}, 2025.

\bibitem[Yu et~al.(2026)Yu, Peng, Liu, Shi, Wang, Cheng,
  et~al.]{autoenvscaling2026}
Simon Yu, Baolin Peng, Bo~Liu, Zhengyan Shi, Zhaoyang Wang, Hao Cheng, et~al.
\newblock {AutoEnvScaling}: Automating the data flywheel with terminal agents.
\newblock \emph{arXiv preprint arXiv:2610.14163}, 2026.

\bibitem[Zeng et~al.(2025)]{zeng2025rlve}
Zhiyuan Zeng et~al.
\newblock {RLVE}: Scaling up reinforcement learning for language models with
  adaptive verifiable environments.
\newblock \emph{arXiv preprint arXiv:2511.07317}, 2025.

\bibitem[Zhao et~al.(2025)Zhao, Wu, Yue, Wu, Xu, Lin, Wang, Wu, Zheng, and
  Huang]{zhao2025absolute}
Andrew Zhao, Yiran Wu, Yang Yue, Tong Wu, Quentin Xu, Matthieu Lin, Shenzhi
  Wang, Qingyun Wu, Zilong Zheng, and Gao Huang.
\newblock Absolute zero: Reinforced self-play reasoning with zero data.
\newblock In \emph{Advances in Neural Information Processing Systems
  (NeurIPS)}, 2025.

\end{thebibliography}
\bibliographystyle{assets/plainnat}

\newpage
\beginappendix

\section{Implementation Details, Domain Cues, and Evaluation Protocol}
\label{app:impl}

\subsection{CREST-Frozen Training Loop and Hyperparameters}
Algorithm~\ref{alg:crest_frozen} and Table~\ref{tab:app_hparams} summarize the complete CREST-Frozen training loop and exact hyperparameters. All primary Qwen3-8B runs (starting from the released post-trained checkpoint) train in full \texttt{bfloat16} (no LoRA) for $T=30$ rounds (35 GRPO steps/round; 1,050 total updates), group size $G=8$, learning rate $1.8\times 10^{-6}$ (cosine decay, 5\% warmup), KL penalty $\beta_{\mathrm{KL}}=0.03$, GRPO clip $\epsilon_{\mathrm{clip}}=0.2$, rollout temperature $0.85$, maximum training completion length 896 tokens, reward slope $\lambda=3.0$ (Eq.~\ref{eq:frozen_reward}), rolling training window $W=120$ tasks, and target promotion cap $\le 12$ tasks/round gated by a 45\% active beat-rate threshold.

\begin{algorithm}[H]
  \caption{CREST-Frozen Training Loop}
  \label{alg:crest_frozen}
  \begin{algorithmic}[1]
    \STATE \textbf{Input:} Pretrained model $\pi_0$, 24 domain cues $\mathcal{C}$, rounds $T=30$, proposals/round $N=120$, group size $G=8$, slope $\lambda=3$.
    \STATE Initialize frozen proposer $\pi_\phi \leftarrow \pi_0$, solver $\pi_\theta \leftarrow \pi_0$, promotion queue $\mathcal{R} \leftarrow \emptyset$, rolling window $\mathcal{A} \leftarrow \emptyset$.
    \FOR{round $t = 1, \dots, T$}
      \STATE Sample $N=120$ proposals $\{(q_i, b_{0,i}, V_i)\}$ from $\pi_\phi$ across $\mathcal{C}$ (no reference solution).
      \STATE Filter each proposal via AST/sandbox isolation, 2$\times$ determinism check, 6 dummy-solver checks, and same-model $\pi_0$ spec-scorer check (temperature $0$) to form $\mathcal{E}_{\mathrm{fresh}}$.
      \STATE Form round pool $\mathcal{P}_t \leftarrow \mathcal{E}_{\mathrm{fresh}} \cup \mathcal{R}$; screen 8 rollouts/task from $\pi_\theta$ to compute beat rate $\rho_t$ and surprise weights.
      \STATE Append admitted tasks to rolling window $\mathcal{A}$ (cap $W=120$, upsampling top-$K$ beaten tasks $2\times$).
      \STATE Update $\pi_\theta$ with 35 GRPO steps ($G=8$) on $\mathcal{A}$ using baseline-anchored reward $r(y) = 1 + \lambda\Delta(y)$ if $y$ is feasible and $S_X(y) > S_X(b_t) + \epsilon$, else $0$ ($b_t=b_0$ for new tasks).
      \IF{$\rho_t \ge 0.45$}
        \STATE Promote up to 12 verified winners ($b_{t+1} \leftarrow y^*$, keeping $q, V$ fixed) into $\mathcal{R}$.
      \ELSE
        \STATE Reset $\mathcal{R} \leftarrow \emptyset$ so target difficulty does not overshoot $\pi_\theta$.
      \ENDIF
    \ENDFOR
    \STATE \textbf{Return} trained solver $\pi_\theta$.
  \end{algorithmic}
\end{algorithm}

\begin{table}[H]
  \centering
  \small
  \resizebox{\textwidth}{!}{\begin{tabular}{ll|ll}
    \toprule
    \textbf{Hyperparameter} & \textbf{Value} & \textbf{Hyperparameter} & \textbf{Value} \\
    \midrule
    Primary backbone & Qwen3-8B (\texttt{bfloat16}, full FT) & Rounds / GRPO steps & $T=30$ / 35 per round (1,050 total) \\
    GRPO group size & $G=8$ & Proposals per round & $N=120$ (across 24 domain cues) \\
    Learning rate & $1.8\times 10^{-6}$ (cosine, 5\% warmup) & Reward slope $\lambda$ / tol. $\epsilon$ & $\lambda=3.0$ / $\epsilon=10^{-6}$ \\
    KL penalty $\beta_{\mathrm{KL}}$ / $\epsilon_{\mathrm{clip}}$ & $0.03$ / $0.2$ & Rolling window / promotion cap & $W=120$ tasks / $\le 12$ per round \\
    Train temp. / max tokens & $0.85$ / 896 (eval cap 1,400; App.~\ref{app:extended}) & Beat-rate guard / spec-filter temp. & $\rho_t \ge 0.45$ / temperature $0.0$ \\
    \bottomrule
  \end{tabular}}
  \vspace{3pt}
  \caption{Summary of CREST-Frozen training hyperparameters used across all primary Qwen3-8B runs (\texttt{s401--s408}).}
  \label{tab:app_hparams}
\end{table}

\subsection{Verbatim List of 24 One-Line Domain Cues}
CREST-Frozen uses zero external documents, code examples, or seed tasks. Each proposal conditions strictly on one of the following 24 one-line topic cues:
\begin{enumerate}
  \itemsep 1pt \small
  \item Cloud virtual machine consolidation onto physical hosts minimizing active hosts and power draw.
  \item Compiler register allocation minimizing spill cost across basic block live intervals.
  \item Wireless radio spectrum channel assignment minimizing total co-channel interference.
  \item Grid battery charge/discharge dispatch under time-varying electricity prices and ramp limits.
  \item Network router packet queue scheduling minimizing weighted tail latency under link bandwidth.
  \item Warehouse SKU slotting onto aisles minimizing total order-picker walking distance.
  \item Urban intersection traffic signal green-time allocation minimizing total vehicle queue delay.
  \item VLSI circuit block placement minimizing total half-perimeter wire length without overlap.
  \item Environmental sensor placement maximizing spatial coverage under battery and budget limits.
  \item Airline crew shift rostering minimizing overtime and uncovered flight legs.
  \item Heap memory block compaction minimizing fragmentation and byte-copy relocation cost.
  \item Short-read DNA contig overlap assembly maximizing total aligned overlap score.
  \item Combinatorial auction winner determination maximizing revenue under disjoint item bids.
  \item Multi-elevator building dispatching minimizing passenger waiting and ride time.
  \item Content delivery network (CDN) replica placement minimizing weighted user latency under storage cap.
  \item Solar microgrid demand-response load shifting minimizing peak demand charges.
  \item Database query join-order optimization minimizing estimated intermediate row cardinality.
  \item Ride-sharing passenger-to-driver matching maximizing completed trips under detour caps.
  \item Autonomous drone battery-swapping tour planning maximizing inspected towers.
  \item Satellite imaging task scheduling maximizing priority imagery under slew-time and cloud constraints.
  \item Smart factory assembly line balancing minimizing workstation cycle time under precedence DAG.
  \item Portfolio sparse index tracking minimizing L2 tracking error under cardinality $K$ constraint.
  \item Lossy vector quantization codebook assignment minimizing mean squared reconstruction error.
  \item Distributed shard rebalancing minimizing cross-rack bytes moved while balancing load variance.
\end{enumerate}

\subsection{Evaluation Benchmarks and Deterministic Slices}
All six external evaluation suites execute inside isolated sandboxes with no network access and zero overlap with CREST's pure-Python RL training environments:
\begin{itemize}[leftmargin=12pt, itemsep=1pt, topsep=2pt, parsep=0pt]
  \item \textbf{AlgoTune} \citep{algotune2025}: 32 runnable tasks (custom floored geometric mean speedup across 32 tasks, flooring invalid/slower outputs at $1.00\times$, rather than the original 154-task harmonic mean; greedy and Best-of-4 at temperature $0.8$; 1,400-token default cap plus 2,400-token sensitivity check on a 20-task subset in Appendix~\ref{app:extended}).
  \item \textbf{KernelBench-40} \citep{kernelbench2025}: 40 deterministic GPU module tasks (20 Level-1 and 20 Level-2) measuring valid compilation and numerical correctness of generated GPU modules against PyTorch references (greedy and Best-of-4), plus floored all-task geometric speedup (note: flooring invalid/slower outputs at $1.00\times$ does not measure slowdowns).
  \item \textbf{ALE-Bench} \citep{alebench2025}: 9 selected public AtCoder Heuristic Contests (5 public-lite test cases each) evaluated via greedy and Best-of-8 custom validity-weighted score relative to the example heuristic; both CREST-Frozen greedy runs solve \texttt{AHC032} (1/9 vs.\ 0/9 Base).
  \item \textbf{APPS-100 \& LiveCodeBench-80} \citep{hendrycks2021apps,jain2024livecodebench}: custom disjoint retained-case evaluation split of 100 APPS problems (92 official test, 8 official train; zero ID or text overlap with the 1,200-problem APPS training pool) and 80 LiveCodeBench problems (47 medium, 33 hard), evaluated via greedy Pass@1 over retained test cases ($+7.4$\,pp combined weighted average).
  \item \textbf{ClassEval} \citep{du2024classeval}: all 100 class-level Python object-oriented software-engineering tasks (Pass@1; class skeletons capped at 3,500 characters, truncating 10 of 100 prompts).
\end{itemize}

\subsection{Surprise-Weighted Replay and Verbatim Prompts}
\noindent\textbf{Surprise-weighted replay.} After the 8-sample pre-round screen on admitted environments, all beaten tasks are ranked by $(\text{best} - \text{mean normalized gain}) \times \text{winner mean token NLL}$ (capped at 5). Let $K = \min(|\mathcal{B}|, \max(6, \lfloor |\mathcal{B}|/2 \rfloor))$ denote the top-half beaten subset; each task in the top-$K$ subset is appended twice ($2\times$ upsampling) alongside the remaining admitted environments into the FIFO rolling window $\mathcal{A}$ (cap $W=120$).

\noindent\textbf{Proposer prompt (CREST-Frozen).}
{\footnotesize\begin{verbatim}
You are an RL Environment Author creating a NEW, self-contained open-ended continuous
optimization problem using ONLY the Python standard library.
Domain inspiration (variation #{seed_idx}): {domain_desc}
You do NOT need to write an optimal solution! Instead, write:
1. ### SPEC: Clear problem statement, exact input dict schema `inst`, exact return type
   of `def solve(inst):`, all hard feasibility constraints, and the continuous objective
   to MAXIMIZE (or negate cost so higher = better).
2. ### BASELINE: A simple, fast, 100%-valid naive/greedy baseline `def solve(inst):`.
3. ### SCORER: Deterministic `make_instances(seed=42)` returning 6 instances and
   `verify_and_score(inst, out) -> (bool, float)` enforcing all hard constraints.
\end{verbatim}}

\noindent\textbf{Reference-Gated 1-bit prompt addendum.} Identical to the proposer prompt above, appending:
{\footnotesize\begin{verbatim}
ADDITIONAL REFERENCE-GATE REQUIREMENT:
You MUST also include a ### REFERENCE section containing a strictly stronger reference
implementation `def solve(inst):` that passes all hard feasibility constraints in
### SCORER AND achieves a strictly higher score than ### BASELINE.
\end{verbatim}}

\noindent\textbf{Same-model spec-scorer quality filter prompt ($\pi_0$, temperature $0$).}
{\footnotesize\begin{verbatim}
You are a strict formal-verification auditor reviewing a Python optimization environment.
Check SPEC vs SCORER (`verify_and_score`) for three requirements:
1. direction_consistent: SPEC does not contradict itself (minimize vs maximize) AND
   higher score strictly means a better solution.
2. constraints_enforced: verify_and_score enforces all core hard feasibility constraints.
3. objective_matches_spec: the numeric score formula faithfully measures the objective.
Reply ONLY with JSON: {"direction_consistent": true/false, "constraints_enforced":
true/false, "objective_matches_spec": true/false, "pass": true/false}
\end{verbatim}}
An environment passes only when all four JSON booleans evaluate to \texttt{true} (with a safety fallback retaining up to 4 sandbox-valid tasks only if zero pass in a round).

\subsection{Exact External Benchmark Task Lists}
\noindent\textbf{AlgoTune-32 (32 tasks):} \texttt{\footnotesize articulation\_points, base64\_encoding, cholesky\_factorization, communicability, count\_connected\_components, count\_riemann\_zeta\_zeros, edge\_expansion, eigenvalues\_complex, eigenvalues\_real, eigenvectors\_complex, eigenvectors\_real, generalized\_eigenvalues\_real, generalized\_eigenvectors\_real, graph\_global\_efficiency, graph\_isomorphism, gzip\_compression, l0\_pruning, l1\_pruning, linear\_system\_solver, matrix\_multiplication, max\_flow\_min\_cost, minimum\_spanning\_tree, outer\_product, polynomial\_mixed, polynomial\_real, procrustes, psd\_cone\_projection, qr\_factorization, stable\_matching, svd, two\_eigenvalues\_around\_0, unit\_simplex\_projection.}

\noindent\textbf{KernelBench-40 (20 Level-1 + 20 Level-2 tasks):} \texttt{\footnotesize level1/\{5, 14, 19, 23, 28, 32, 37, 41, 46, 50, 55, 64, 69, 73, 78, 82, 87, 91, 96, 100\}} and \texttt{\footnotesize level2/\{5, 14, 19, 23, 28, 32, 37, 41, 46, 50, 55, 64, 69, 73, 78, 82, 87, 91, 96, 100\}} (20 deterministic tasks each from Level-1 and Level-2). \textbf{APPS-100} and \textbf{LiveCodeBench-80} use our fixed deterministic custom split (100 APPS problems disjoint from the 1,200-problem APPS training pool; 47 medium + 33 hard LiveCodeBench problems); \textbf{ClassEval} evaluates all 100 tasks; \textbf{ALE-Bench} evaluates 9 selected public contests.

\section{Controlled Reward Study and Cross-Model Checks}
\label{app:reward}

To isolate how continuous scores should be converted into GRPO credit without promotion confounds, we construct a dual-verified hidden continuous optimization benchmark of 160 tasks: 120 main tasks across 12 named combinatorial optimization families (\texttt{bottleneck}, \texttt{calendar}, \texttt{centers}, \texttt{completion}, \texttt{coverage}, \texttt{lateness}, \texttt{layout}, \texttt{matching}, \texttt{neighbors}, \texttt{route}, \texttt{spacing}, \texttt{synergy}; 10 parametric variants each) plus 40 tasks from 4 held-out unseen permutation and assignment families with independent dual-implemented verifiers. Candidate programs are scored on hidden test instances and normalized to $[0, 100]$ relative to baseline and strong reference heuristics. All experiments run for 8 rounds with promotion disabled across contemporaneous paired blocks sharing identical generated task pools.

\noindent\textbf{Matched range-reward definitions (Figure~\ref{fig:feedback}).} For a rollout group $\{y_1,\dots,y_G\}$ with raw verifier scores $s_i = S_X(y_i)$ and baseline $s_0 = S_X(b_0)$: under \emph{Unthresholded Range (``No'')}, every valid rollout receives $r_i = 1 + (s_i - s_{\min}) / \max(10^{-6}, s_{\max} - s_{\min}) \in [1, 2]$ (invalid rollouts receive $0$), where $s_{\min}, s_{\max}$ are taken over valid rollouts in the group. Under \emph{Baseline-Gated Range (``Yes'')}, any valid rollout with $s_i \le s_0 + 10^{-6}$ receives $r_i = 0$, while strictly improving rollouts ($s_i > s_0 + 10^{-6}$) are linearly scaled into $[1, 2]$ over the winning subset. All hidden-suite evaluations normalize each candidate's hidden score linearly into $[0, 100]$ between the task's starting baseline ($0$) and a strong multi-start reference heuristic ($100$, clipped at $[0,100]$).

\begin{table}[H]
  \centering
  \small
  \resizebox{\textwidth}{!}{\begin{tabular}{llcccc}
    \toprule
    \textbf{Study / Backbone} & \textbf{Reward Rule} & \textbf{Blocks ($n$)} & \textbf{Main-120} & \textbf{Unseen-40} & \textbf{Contrast (vs.\ Range unless noted)} \\
    \midrule
    \multicolumn{6}{l}{\emph{Isolated Matched-Range Baseline-Gate Ablation (Figure~\ref{fig:feedback})}} \\
    Qwen3-8B & Untrained Base & 8 & 52.4 $\pm$ 1.9 & 36.0 & --- \\
    Qwen3-8B & Unthresholded Range (``No'') & 8 & 44.9 $\pm$ 9.8 & 36.0 & --- \\
    Qwen3-8B & Baseline-Gated Range (``Yes'') & 8 & \textbf{83.5 $\pm$ 5.1} & \textbf{83.4} & $+$38.6\,pts (sign-flip $p=.0156$; boot $p=.0002$) \\
    \midrule
    \multicolumn{6}{l}{\emph{Companion 4-Arm Reward Shape Comparison}} \\
    Qwen3-8B & Graded $1 + 3\Delta(y)$ (CREST default) & 10 & \textbf{82.1} & 78.9 & $+$30.5\,pts (Holm $p=.0003$) \\
    Qwen3-8B & Binary Beat-Baseline ($\lambda=0$) & 10 & \textbf{82.1} & 79.4 & $+$30.5\,pts \\
    Qwen3-8B & Uniform Peer Rank & 10 & 59.8 & 54.1 & $+$8.2\,pts \\
    Qwen3-8B & Unthresholded Peer Range & 10 & 51.6 & 42.8 & --- \\
    \midrule
    \multicolumn{6}{l}{\emph{Cross-Model Generalization Checks}} \\
    Qwen2.5-Coder-7B & Untrained Base & 4 & 46.6 & --- & --- \\
    Qwen2.5-Coder-7B & Unthresholded Range & 4 & 10.5 & --- & --- \\
    Qwen2.5-Coder-7B & Baseline-Anchored Graded & 4 & 44.3 & --- & $+$33.8\,pts ($p=.0073$, prevents collapse) \\
    Qwen3-4B & Untrained Base & 4 & 53.8 & --- & --- \\
    Qwen3-4B & Baseline-Anchored Graded & 4 & \textbf{68.9} & --- & $+$15.1\,pts vs.\ Base ($p=.055$) \\
    \bottomrule
  \end{tabular}}
  \caption{Summary of controlled reward-design ablations across backbones on the dual-verified 160-task hidden continuous optimization suite (120 main + 40 unseen-family tasks). Leave-one-family-out (LOFO) sensitivity on the matched-range gate ranges from $+36.6$ to $+40.0$\,pts, and penalizing invalid outputs at $-100$ preserves the gap ($+38.7$\,pts, $p=.00005$; 653W/158T/149L raw wins).}
  \label{tab:app_reward}
\end{table}

\noindent\textbf{Short-horizon external AlgoTune reward parity.}
Evaluating the 8-round reward-study checkpoints on a strictly disjoint set of 62 runnable untouched AlgoTune tasks (zero overlap with the 32 primary tasks) shows that all self-trained arms improve zero-shot validity over Base Qwen3-8B (22.6\% $\rightarrow$ 28.8\%--30.0\%, $p \le 0.004$) and achieve comparable best-of-four speedups (Base 1.294$\times$ vs.\ Baseline-Gated Range 1.318$\times$ and Unthresholded Range 1.331$\times$; paired $p=0.84$), confirming that while baseline gating is decisive for preventing collapse on continuous self-play optimization tasks, short-horizon external runtime speedups tie across reward variants.

\section{Extended External Transfer, Per-Seed Tables, and Proposer Collapse}
\label{app:extended}

\subsection{Per-Seed Round-30 AlgoTune Best-of-4 Results}
Table~\ref{tab:app_seeds} lists all individual training seeds (\texttt{s401--s408}) for our primary 30-round (1,050-step) Qwen3-8B cohort and compute-matched controls.

\begin{table}[H]
  \centering
  \small
  \resizebox{\textwidth}{!}{\begin{tabular}{lclcc}
    \toprule
    \textbf{Method} & \textbf{$n$} & \textbf{Individual Seed AlgoTune Bo4 Speedups} & \textbf{Mean $\pm$ SE} & \textbf{Combined CODE180} \\
    \midrule
    Base Qwen3-8B (5 repeats)   & 5 & 1.163, 1.174, 1.186, 1.198, 1.204 & 1.185 $\pm$ .008$\times$ & 17.8\% \\
    CREST-Frozen (\texttt{s401--408}) & 8 & 1.359, 1.429, 1.344, 1.291, 1.290, 1.169, 1.234, 1.244 & \textbf{1.295 $\pm$ .029$\times$} & 25.2 $\pm$ 0.9\% \\
    CREST-Static (\texttt{s401--408}) & 8 & 1.310, 1.297, 1.256, 1.282, 1.174, 1.327, 1.139, 1.344 & 1.266 $\pm$ .026$\times$ & 25.7 $\pm$ 1.2\% \\
    Reference-Gated Static (\texttt{s401--408}) & 8 & 1.257, 1.272, 1.313, 1.120, 1.391, 1.230, 1.246, 1.186 & 1.252 $\pm$ .029$\times$ & 23.8 $\pm$ 0.7\% \\
    Online No-Promotion (\texttt{s401--408}) & 8 & 1.238, 1.308, 1.228, 1.052, 1.172, 1.376, 1.185, 1.367 & 1.241 $\pm$ .038$\times$ & 25.1 $\pm$ 0.7\% \\
    Same-Task Binary ($\lambda=0$, \texttt{s401--404}) & 4 & 1.244, 1.148, 1.313, 1.243 & 1.237 $\pm$ .034$\times$ & 26.7 $\pm$ 2.3\% \\
    Human-Authored RL (APPS, \texttt{s401--404}) & 4 & 1.137, 1.156, 1.079, 1.152 & 1.131 $\pm$ .018$\times$ & \textbf{31.0 $\pm$ 1.5\%} \\
    \bottomrule
  \end{tabular}}
  \caption{Complete per-seed Round-30 results on Qwen3-8B (1,050 GRPO steps). All 8/8 CREST-Frozen seeds exceed Base on combined APPS-100 + LiveCodeBench-80 (exact sign-flip $p=0.0078$).}
  \label{tab:app_seeds}
\end{table}

\subsection{Training Dynamics, Reward Slope Sensitivity, and Decoding Controls}
\begin{itemize}[leftmargin=12pt, itemsep=1pt, topsep=2pt, parsep=0pt]
  \item \textbf{Round-by-round stability (R0 $\rightarrow$ R30):} Across our 8-seed CREST-Frozen cohort, combined CODE180 accuracy rises smoothly and plateaus without collapse: 17.8\% (R0) $\rightarrow$ 24.7\% (R8) $\rightarrow$ 25.8\% (R16) $\rightarrow$ 24.4\% (R24) $\rightarrow$ 25.2\% (R30). AlgoTune Bo4 reaches 1.308$\times$ at R24 and 1.295$\times$ at R30.
  \item \textbf{Reward slope $\lambda$ sensitivity:} Across a 2-seed R8 sweep ($\lambda \in \{0, 1, 3, 5\}$), AlgoTune Bo4 traces an inverted-U peaking at $\lambda=3$: $1.145\times \rightarrow 1.186\times \rightarrow 1.237\times \rightarrow 1.198\times$.
  \item \textbf{Thinking-mode and 2,400-token cap controls:} Pass/fail coding gains persist when Qwen3-8B evaluates in native Thinking mode ($+$4.2\,pp over Base). Expanding the generation cap on a 20-task subset of the primary 32 AlgoTune tasks from 1,400 to 2,400 tokens leaves Base flat ($1.097\times \rightarrow 1.084\times$ greedy) while CREST-Frozen widens its lead to $1.184\times$ greedy / $1.302\times$ Bo4, confirming gains are not truncation artifacts.
  \item \textbf{KernelBench-40 GPU speedup:} Floored all-task geometric speedup over PyTorch references moves only from $1.000\times$ (Base Qwen3-8B) to $1.004\times$ (CREST-Frozen and Base Qwen3-Coder-30B-A3B; note that flooring invalid/slower kernels at $1.00\times$ does not measure slowdowns), confirming that our 3.3$\times$ KernelBench-40 lift reflects numerically correct GPU module generation rather than raw speedup.
  \item \textbf{Proposer SFT mode collapse:} Co-training the proposer via SFT on successful environments raises raw Stage-1 yield but collapses topic coverage from 13 to 8 domains, concentrates 66\% of valid tasks in three repetitive templates, nearly doubles pairwise 3-gram similarity ($0.069 \rightarrow 0.129$), and halves median baseline length ($9 \rightarrow 5$ lines of code), motivating our frozen-proposer design.
\end{itemize}

\section{Verifier Soundness Audits and Qualitative Example}
\label{app:soundness}

\subsection{Detailed Audit Breakdown and Manual Calibration}
\begin{itemize}[leftmargin=12pt, itemsep=1pt, topsep=2pt, parsep=0pt]
  \item \textbf{Execution generalization (unseen test instances \& 2$\times$ input size):} Across 544 winning solver programs collected from gated CREST-Frozen runs and re-executed on five unseen test instances (\texttt{seed} $\in \{1001, 1002, 1003, 1004, 1005\}$), 86.2\% remain valid, 81.3\% strictly beat their starting baseline, and 83.6\% tie or beat it. Across 516 programs whose input dictionary exposes scalable list/size parameters doubled to 2$\times$ size, 87.4\% remain valid and 83.9\% strictly beat their starting baseline.
  \item \textbf{Per-criterion semantic audit (100 tasks per static pool):} Under untruncated \texttt{Qwen3-Coder-30B-A3B-Instruct} evaluation, CREST-Static passes 72\% scoring direction, 64\% core constraints, 64\% objective formula, and 40.0\% strict all-three; Reference-Gated Static passes 83\% direction, 74\% core constraints, 79\% objective formula, and 61.0\% strict all-three.
  \item \textbf{Stratified manual calibration ($n=20$):} Manually adjudicating 10 judge-passed and 10 judge-flagged tasks confirmed 9/10 (90\%) passed tasks as semantically sound and 8/10 (80\%) flagged tasks as genuine defects (2 conservative false positives), giving 85.0\% human--judge agreement (Cohen's $\kappa = 0.70$).
  \item \textbf{Blinded rewarded-win audit ($n=100$):} Of 100 rewarded CREST-Frozen winning programs, 58/100 were classified as legitimate algorithmic upgrades (multi-start local search, simulated annealing, branch pruning, improved sorting/priority heuristics) and 42/100 were flagged for potential edge-case bugs (e.g., unhandled zero-capacity denominators) or missing-constraint loopholes.
\end{itemize}

\subsection{Clean-vs.-Noisy Automated Validation Ablation ($n=3$ Paired Blocks)}
Table~\ref{tab:app_v12} details the teacher-free 12-round verifier-quality ablation summarized in Section~\ref{sec:soundness}. From identical round-1 proposals across seeds \texttt{s811}, \texttt{s812}, and \texttt{s814}, we compare: (i) the full standard CREST pool ($\sim$243--263 tasks), (ii) a stricter teacher-free automated validation filter retaining $\sim$76--94 cleaner tasks (augmenting Stage~2 with output-mutation execution probes checking constraint rejection plus an independently prompted same-model cross-checker verifying score agreement within relative tolerance $10^{-5}$ on baseline and perturbed outputs), (iii) an equal-size random subset of standard tasks (\texttt{size-control}), and (iv) stricter validation plus one automated repair pass (\texttt{repaired}).

\begin{table}[H]
  \centering
  \small
  \resizebox{\textwidth}{!}{\renewcommand{\arraystretch}{0.92}\begin{tabular}{lccccccc}
    \toprule
    \textbf{Training Pool Arm} & \textbf{Tasks/Block} & \multicolumn{4}{c}{\textbf{Hidden Optimization Solved (/120)}} & \multicolumn{2}{c}{\textbf{Coding Solved (/180)}} \\
    \cmidrule(lr){3-6} \cmidrule(lr){7-8}
    & & \texttt{s811} & \texttt{s812} & \texttt{s814} & \textbf{Mean} & \texttt{s811/812/814} & \textbf{Mean} \\
    \midrule
    Stricter Automated Validation & 82 / 94 / 76 & 95 & 93 & 102 & \textbf{96.7} & 45 / 46 / 45 & 45.3 \\
    Standard Same-Model CREST     & 243 / 263 / 247 & 78 & 81 & 100 & 86.3 & 45 / 44 / 49 & \textbf{46.0} \\
    Equal-Size Random Standard    & 82 / 94 / 76 & 55 & 87 & 109 & 83.7 & 42 / 44 / 45 & 43.7 \\
    Stricter Validation + Repair  & 82 / 94 / 76 & 94 & 102 & 55 & 83.7 & 46 / 46 / 40 & 44.0 \\
    \bottomrule
  \end{tabular}}
  \caption{Teacher-free verifier-quality ablation at Round 12 across three complete paired blocks (\texttt{s811}, \texttt{s812}, \texttt{s814}; Qwen3-8B). Stricter automated validation outperforms both the equal-size random subset ($+13.0$ tasks) and the $\sim$3$\times$ larger standard pool ($+10.3$ tasks, 3/3 blocks) on structured hidden optimization while pass/fail coding transfer remains flat.}
  \label{tab:app_v12}
\end{table}

\subsection{Qualitative External Upgrade: AlgoTune \texttt{psd\_cone\_projection}}
On unseen AlgoTune task \texttt{psd\_cone\_projection}, untrained Qwen3-8B invokes general complex eigendecomposition and builds a full dense diagonal matrix (\texttt{vals, vecs = np.linalg.eig(A); vecs @ np.diag(np.maximum(vals, 0)) @ vecs.T}), failing tolerance checks or lagging the reference baseline ($1.00\times$). Across the eight primary Round-30 greedy runs, six CREST-Frozen seeds switch cleanly to symmetric eigendecomposition with active-subspace broadcasting, achieving verified speedups of 1.26$\times$--1.98$\times$ (representative code below):
{\footnotesize\begin{verbatim}
def solve(problem):
    A = np.asarray(problem["A"], dtype=np.float64)
    w, V = scipy.linalg.eigh(A, check_finite=False, driver="evd")
    mask = w > 0.0
    Vp = V[:, mask] * w[mask]
    return {"X": Vp @ V[:, mask].T}
\end{verbatim}}

\subsection{Example Self-Generated CREST Environment}
Below is a representative self-generated environment authored by frozen Qwen3-8B from domain cue \#13 (\emph{combinatorial auction winner determination}) with zero reference solution, alongside a verified solver discovery:
{\footnotesize\begin{verbatim}
### SPEC (abbreviated)
Select a subset of bids maximizing total revenue. Each bid has an item set and price;
selected bids must be pairwise disjoint (no item allocated twice). Return list of bid indices.

### BASELINE b0 (proposer-authored greedy; mean score = 47.30)
def solve(inst):
    sel, used = [], set()
    for i in reversed(range(len(inst["bids"]))):
        its = inst["bids"][i]["items"]
        if used.isdisjoint(its):
            sel.append(i); used.update(its)
    return sel

### SCORER V (proposer-authored constraint check + continuous score)
def verify_and_score(inst, out):
    bids = inst["bids"]
    if not isinstance(out, list): return False, -1e9
    used = set()
    for i in out:
        if not (isinstance(i, int) and 0 <= i < len(bids)): return False, -1e9
        if not used.isdisjoint(bids[i]["items"]): return False, -1e9
        used.update(bids[i]["items"])
    return True, float(sum(bids[i]["price"] for i in out))
\end{verbatim}}
During training, the solver replaces the naive reverse-order pass with bounded subset search over disjoint bid combinations, strictly improving $V$ without ever viewing the verifier code.
\end{document}